\documentclass[10pt,twocolumn,letterpaper]{article}

\usepackage[pagenumbers]{iccv}   

\usepackage{cuted}               
\usepackage{bm}
\usepackage{amsthm}
\usepackage{multirow}
\usepackage{array}
\usepackage{algorithm}
\usepackage{algpseudocode}
\usepackage{tikz}
\usetikzlibrary{arrows.meta,positioning,shapes.geometric,calc}
\usepackage{microtype}

\renewcommand{\paragraph}[1]{\vspace{.45em}\noindent\textbf{#1}}

\definecolor{iccvblue}{rgb}{0.21,0.49,0.74}
\definecolor{clsone}{RGB}{31,110,170}
\definecolor{clstwo}{RGB}{214,116,20}
\usepackage[pagebackref,breaklinks,colorlinks,allcolors=iccvblue]{hyperref}
\usepackage[capitalize]{cleveref}
\hypersetup{pdftitle={From Subspaces to Manifolds: Local Range-Null Decompositions for Domain Generalization},
            pdfauthor={Aristeidis Bifis, Emmanouil Z. Psarakis}}

\def\confName{ICCV}
\def\confYear{2027}

\theoremstyle{plain}
\newtheorem{proposition}{Proposition}
\newtheorem{lemma}{Lemma}
\newtheorem{corollary}{Corollary}
\theoremstyle{definition}
\newtheorem{remark}{Remark}
\crefname{remark}{Remark}{Remarks}

\newcommand{\R}{\mathbb{R}}
\newcommand{\Sd}{\mathbb{S}^{d-1}}
\newcommand{\vz}{\mathbf{z}}
\newcommand{\vx}{\mathbf{x}}
\newcommand{\vv}{\mathbf{v}}
\newcommand{\vp}{\mathbf{p}}
\newcommand{\vc}{\mathbf{c}}
\newcommand{\vmu}{\bm{\mu}}
\newcommand{\I}{\mathbf{I}}
\newcommand{\T}{^{\top}}
\newcommand{\U}{\mathbf{U}}
\newcommand{\W}{\mathbf{W}}
\newcommand{\Nm}{\mathbf{N}}
\newcommand{\Rm}{\mathbf{R}}
\newcommand{\Sm}{\mathbf{S}}
\newcommand{\Dm}{\bm{\Delta}}
\newcommand{\dlt}{\bm{\delta}}
\newcommand{\ellv}{\bm{\ell}}
\newcommand{\psiv}{\bm{\psi}}
\newcommand{\Nb}{\widetilde{\mathbf{N}}}
\newcommand{\charts}{\mathcal{A}}
\newcommand{\Ik}{\mathcal{I}_k}
\newcommand{\Logm}[2]{\operatorname{Log}_{#1}\!\left(#2\right)}
\newcommand{\Expm}[2]{\operatorname{Exp}_{#1}\!\left(#2\right)}
\newcommand{\PT}[2]{\Gamma_{#1\to#2}}
\newcommand{\PR}[1]{\mathbf{P}_{\mathcal{R}}(#1)}
\newcommand{\PN}[1]{\mathbf{P}_{\mathcal{N}}(#1)}
\newcommand{\norm}[1]{\lVert#1\rVert}
\newcommand{\fro}[1]{\lVert#1\rVert_{F}}
\newcommand{\abs}[1]{\lvert#1\rvert}
\newcommand{\Lrm}{\mathcal{L}_{\mathcal{R}}^{\mathcal{M}}}
\newcommand{\Lnm}{\mathcal{L}_{\mathcal{N}}^{\mathcal{M}}}
\newcommand{\Lsm}{\mathcal{L}_{\mathrm{SM}}}
\newcommand{\neff}{n^{\mathrm{eff}}}
\newcommand{\spn}{\operatorname{span}}

\newcommand{\mrnclass}{%
  \draw[gray!45, line width=0.5pt] plot[domain=-2.25:2.25, samples=40] (\x, {0.25*(\x)*(\x)});
  \foreach \x in {-2,-1.6,-1.2,-0.8,-0.4,0,0.4,0.8,1.2,1.6,2} {
    \node[dmone] at ({\x}, {0.25*(\x)*(\x)}) {};
    \node[dmtwo] at ({\x - 0.225*(\x)/sqrt(1+0.25*(\x)*(\x))},
                    {0.25*(\x)*(\x) + 0.45/sqrt(1+0.25*(\x)*(\x))}) {};
  }%
}

\title{From Subspaces to Manifolds:\\Local Range--Null Decompositions for Domain Generalization}

\author{Aristeidis Bifis \qquad Emmanouil Z.~Psarakis\\
Computer Engineering \& Informatics Department, University of Patras, Greece\\
{\tt\small \{bifis, psarakis\}@ceid.upatras.gr}
}

\begin{document}
\maketitle

\begin{strip}
\centering
\begin{tikzpicture}[
  dmone/.style={circle, draw=clsone!80!black, fill=clsone!35, inner sep=0pt, minimum size=4.2pt},
  dmtwo/.style={regular polygon, regular polygon sides=3, draw=clsone!80!black, fill=white,
                inner sep=0pt, minimum size=6.2pt, line width=0.5pt},
  query/.style={star, star points=5, star point ratio=2.25, draw=black, fill=clstwo!30,
                inner sep=0pt, minimum size=9pt, line width=0.5pt},
  proj/.style={circle, draw=black, fill=white, inner sep=0pt, minimum size=4.8pt, line width=0.7pt},
  nul/.style={-{Latex[length=1.9mm,width=1.5mm]}, line width=0.9pt, draw=clstwo!85!black},
  fnul/.style={-{Latex[length=1.6mm,width=1.3mm]}, line width=0.7pt, draw=clstwo!45},
  anc/.style={circle, fill=black, inner sep=0pt, minimum size=3.2pt},
  fanc/.style={circle, fill=black!35, inner sep=0pt, minimum size=3pt},
  chr/.style={draw=gray!65, densely dotted, line width=0.5pt},
  lab/.style={font=\small}
]
\begin{scope}
  \mrnclass
  \foreach \x in {-1.6,0,1.6} {
    \node[anc] at ({\x}, {0.25*(\x)*(\x)}) {};
    \draw[nul] ({\x}, {0.25*(\x)*(\x)}) -- ++(0, 0.62);
  }
  \node[lab] at (0,-0.95) {(a) Flat: one null space everywhere};
\end{scope}
\begin{scope}[xshift=5.85cm]
  \mrnclass
  \foreach \x in {-1.6,0,1.6} {
    \draw[chr] ({\x}, {0.25*(\x)*(\x)}) circle (0.58);
    \node[anc] at ({\x}, {0.25*(\x)*(\x)}) {};
    \draw[nul] ({\x}, {0.25*(\x)*(\x)}) --
      ++({-0.31*(\x)/sqrt(1+0.25*(\x)*(\x))}, {0.62/sqrt(1+0.25*(\x)*(\x))});
  }
  \node[lab] at (0,-0.95) {(b) Ours: a field of local null spaces};
\end{scope}
\begin{scope}[xshift=11.7cm]
  \mrnclass
  \foreach \x in {-1.6,0} {
    \node[fanc] at ({\x}, {0.25*(\x)*(\x)}) {};
    \draw[fnul] ({\x}, {0.25*(\x)*(\x)}) --
      ++({-0.31*(\x)/sqrt(1+0.25*(\x)*(\x))}, {0.62/sqrt(1+0.25*(\x)*(\x))});
  }
  \coordinate (pa) at (0.8,0.16);
  \coordinate (Ta) at (0.9285,0.3714);   
  \coordinate (Na) at (-0.3714,0.9285);  
  \coordinate (zq) at ($(pa)+0.55*(Ta)+0.80*(Na)$);
  \coordinate (zh) at ($(pa)+0.55*(Ta)$);
  \draw[chr] (pa) circle (0.58);
  \draw[nul] (pa) -- ($(pa)+0.62*(Na)$) node[pos=1, left=-1pt, font=\scriptsize] {$\mathbf U_a$};
  \draw[line width=1.0pt, black!70] (pa) -- (zh);
  \draw[-{Latex[length=1.7mm,width=1.4mm]}, densely dashed, line width=0.8pt, clstwo!85!black]
    (zq) -- (zh);
  \node[anc] at (pa) {};
  \node[font=\scriptsize, below right=-1pt] at (pa) {$\mathbf p_a$};
  \node[proj] at (zh) {};
  \node[font=\scriptsize, below right=0pt] at (zh) {$\hat{\mathbf z}$};
  \node[query] at (zq) {};
  \node[font=\scriptsize, right=2pt] at (zq) {$\mathbf z$};
  \node[lab] at (0,-0.95) {(c) Routing and projecting a query};
\end{scope}
\end{tikzpicture}
\captionsetup{hypcap=false}

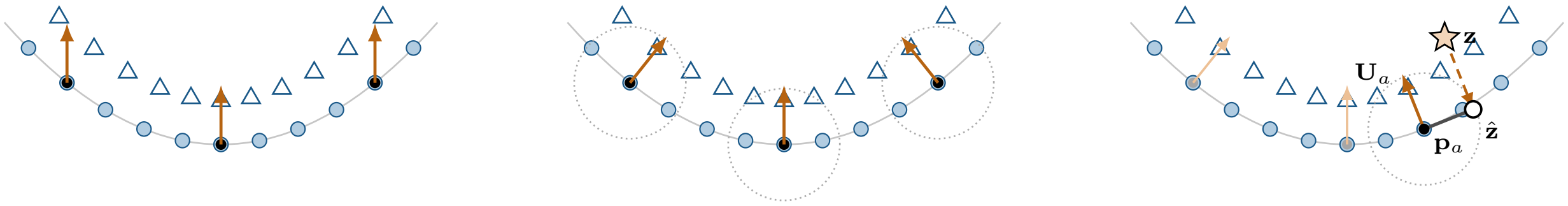
\captionof{figure}{\textbf{Local range--null decompositions.} One class, drawn as a curved region,
in two source domains (circles and triangles); a change of domain moves a sample in a direction
that depends on where it sits in the class. (a)~A learned linear projection has one null space
(arrows) and must use it everywhere: aligned with the domain displacement at the centre of the
class, misaligned at both ends. (b)~We attach a null space to each chart (dotted circles, anchors
as dots), estimated from the local displacement between domains, so the discarded direction
turns with the class. (c)~A query from an unseen domain (star) is compared with every chart after
the chart's null directions are removed (quotient residual, solid), and the blended null
projection suppresses its displacement along the local nuisance direction (dashed), returning it
towards its class (open circle, before renormalization).}
\captionsetup{hypcap=true}
\label{fig:teaser}
\end{strip}

\begin{abstract}
Frozen foundation-model embeddings are a strong starting point for domain generalization, which
leaves the question of what a classifier fitted on them should discard. A learned linear
range--null decomposition answers it globally, keeping class structure in the row space of a fat
projection and sending within-class, domain-dependent variation to its null space. A single
decomposition, however, cannot follow a domain shift whose direction changes across a class. We
replace it with a field of local decompositions on the unit hypersphere of normalized embeddings.
At each chart of a source-fitted class atlas, the displacements between source domains are
measured in the tangent space, pooled toward their class with a reliability learned by
cross-fitting, and absorbed by a null space whose dimension is bounded by what the source domains
identify and which is kept away from the directions toward rival classes. A query is routed
through all charts without domain labels, projected through the blended null operator, and
classified by a closed-form, tangent-regularized ridge head; no network is trained. Each chart
carries an exact range--null decomposition, and a constant field reduces to a single global
decomposition.
On frozen DINOv3 embeddings under the full DomainBed protocol, the method attains the best
four-benchmark average under both source-only selection criteria, $79.2\%$ with training-domain
validation and $79.0\%$ with leave-one-domain-out selection, against $78.2\%$ and $78.7\%$ for the
global decomposition and $77.6\%$ for a linear probe, and it improves on the global decomposition
on PACS, VLCS and Office-Home under all three criteria.
\end{abstract}

\section{Introduction}
\label{sec:intro}

Domain generalization (DG) asks a classifier trained on several labeled source domains to perform
well on a target domain that is never observed during training~\cite{muandet2013domain,
gulrajani2020search}. Large pretrained backbones have changed the starting point of this problem.
Under the DomainBed protocol~\cite{gulrajani2020search}, the strongest of its baselines with a
fine-tuned ResNet-50 reaches $68.5\%$ on Office-Home under leave-one-domain-out selection, whereas
a linear probe on the frozen CLS token of a DINOv3 ViT-B/16~\cite{simeoni2025dinov3} reaches
$86.5\%$~\cite{bifis2026geometric}. Keeping such a backbone frozen is also principled: fine-tuning
can distort pretrained features and underperform a linear probe out of
distribution~\cite{kumar2022finetuning}, and an embedding computed once can serve many tasks. With
the backbone fixed, generalization has to come from the classifier fitted on the embedding, and in
particular from what that classifier is allowed to ignore.

A principled way to specify what to ignore is a \emph{range--null
decomposition}~\cite{bifis2023developing,bifis2025orthocnn,bifis2026geometric}. A fat linear
operator $\W\in\R^{m\times d}$, $m<d$, splits the representation space into its row space and its
null space; requiring the task-relevant signal to lie in the row space and the nuisance in the
null space removes the nuisance from the output of $\W$ without removing the signal. The criterion
was introduced for adversarial robustness, where the nuisance is a perturbation of the
input~\cite{bifis2023developing,bifis2025orthocnn}, and carried over to DG by treating
within-class, domain-dependent variation as the nuisance and class centroids as proxies for the
unobservable domain-invariant signal~\cite{bifis2026geometric}. On frozen DINOv3 embeddings, this
\emph{flat} decomposition improves on a linear probe on all four DomainBed benchmarks under
leave-one-domain-out selection~\cite{bifis2026geometric}.

The decomposition is global: one null space serves every input, which presumes that a change of
domain displaces samples in the same directions wherever they lie in a class. A sketch, however,
differs from a photograph of the same object along a direction that depends on the object, its
pose, subtype or typical background, so the direction of domain change turns along the class
(\cref{fig:teaser}a). A single null space can absorb the average of these directions, or their
span, but where that span overlaps directions that separate classes elsewhere, absorbing it also
discards signal. The same first-order description appears
in the signal proxy: one centroid per class describes a class that occupies one compact region,
but not one spread over a curved region.

We generalize the range--null decomposition from a subspace to a field of subspaces on a manifold
(\cref{fig:teaser}b). Normalized embeddings lie on the unit hypersphere, so the manifold is given
by construction, and we learn a field of local decompositions on it. Each class is covered by
charts found after the estimated domain displacement has been removed, so that charts follow
within-class structure rather than domains. At each chart, the displacements between source
domains are measured in the tangent space and shrunk toward the displacement of the whole class,
with a reliability learned by cross-fitting~\cite{chernozhukov2018double}. A null space whose
dimension is at most one fewer than the number of source domains, the number of directions they
identify, absorbs these displacements; it is kept away from the directions toward rival classes,
which act as a local signal proxy, coupled across the charts of a class, and fitted under
inequality constraints with learned Lagrange multipliers~\cite{sohrabi2024pi}. A query is routed
softly through all charts by a distance that ignores each chart's nuisance directions, so neither
a label nor a domain identifier is needed, and is projected through the blended null operator
(\cref{fig:teaser}c). The classifier receives only features computed after the blended or the
per-chart null projections; it
is a ridge regression~\cite{hoerl1970ridge} with a tangent penalty~\cite{simard1992tangent} along
domain displacements synthesized from the atlas, solved in closed form.

The construction generalizes the flat decomposition rather than replacing it. The projector of
every chart is exactly the range--null projector of a fat operator that is never formed
(\cref{prop:dual}), so the original criterion is stated chart by chart, and a constant field reduces
to one global range--null decomposition followed by normalization (\cref{cor:flat}). The two
parameterizations are dual: the flat method learns the rows of $\W$, which span what is kept, and
we learn the columns that span what is discarded, in each case the smaller side.

On frozen DINOv3 embeddings, under the full DomainBed protocol on four benchmarks and all three
selection criteria, the method attains the best four-benchmark average under both source-only
criteria and improves on the flat decomposition on PACS, VLCS and Office-Home under every
criterion; on PACS it halves the error of the linear probe under both source-only criteria. No
network is trained. Our
contributions are:
\begin{itemize}\setlength{\itemsep}{1pt}\setlength{\parsep}{0pt}
\item A field of local range--null decompositions on the hypersphere of a frozen embedding, exact
  at every chart and reducing to a global decomposition when the field is constant
  (\cref{sec:nullspace}).
\item A source-only procedure that estimates the field, through domain-corrected class charts,
  pooled tangent-space displacements with a cross-fitted reliability, null spaces sized by
  identifiability, rival-class directions as signal proxy and constrained fitting on the
  Grassmannian, and that routes and classifies a query in closed form
  (\cref{sec:atlas,sec:residuals,sec:proxy,sec:objective,sec:routing,sec:head}).
\item An evaluation under the full DomainBed protocol, with the best four-benchmark averages
  under both source-only selection criteria (\cref{sec:experiments}).
\end{itemize}

\section{Related Work}
\label{sec:related}

\paragraph{Domain generalization.} DG methods align source domains in
distribution~\cite{muandet2013domain,sun2016deep,ganin2016domain,li2018domain,li2018deep},
require the predictor or the risk to be invariant across
domains~\cite{arjovsky2019invariant,krueger2021out,sagawa2019distributionally}, perturb feature
statistics~\cite{zhou2021domain}, suppress dominant features~\cite{huang2020self}, average
weights~\cite{cha2021swad,wortsman2022model,arpit2022ensemble}, or adapt at test
time~\cite{iwasawa2021test,wang2021tent}. DomainBed~\cite{gulrajani2020search} fixed datasets,
search budgets and three model-selection criteria, and showed that tuned empirical risk
minimization~\cite{vapnik1999overview} is hard to beat. Most of these methods act through the
feature extractor; alignment losses such as CORAL contribute no gradient once the backbone is
frozen~\cite{bifis2026geometric}, and the remaining freedom lies in the classifier, where our
method operates.

\paragraph{Foundation models for DG.} The choice of pretraining can matter more than the choice
of DG or adaptation method~\cite{kim2022broad}. Since fine-tuning can distort pretrained
features~\cite{kumar2022finetuning}, robust alternatives interpolate
weights~\cite{wortsman2022robust}, regularize toward the pretrained
representation~\cite{cha2022domain}, or adapt the fine-tuning objective of vision--language
models~\cite{goyal2023finetune,shu2023clipood}. Self-supervised
backbones~\cite{caron2021emerging,oquab2024dinov2,simeoni2025dinov3} and language-supervised
ones~\cite{radford2021learning} produce features meant to transfer without fine-tuning. We keep
DINOv3 frozen; all methods compared share its cached embedding, so their differences come from
what is fitted on top of it.

\paragraph{Subspaces, null spaces and domains.} Separating a signal subspace from a noise subspace
is classical in array processing~\cite{schmidt1986multiple}. In domain adaptation, domains are
represented by subspaces related along Grassmannian geodesics~\cite{gopalan2011domain,
gong2012geodesic} or aligned directly~\cite{fernando2013unsupervised}; in DG, classifiers have been
decomposed into shared and domain-specific components~\cite{khosla2012undoing,piratla2020efficient}.
Linear concept erasure removes an attribute with a projection~\cite{ravfogel2020null,
belrose2023leace}, continual learning confines updates to null spaces of earlier
tasks~\cite{saha2021gradient,wang2021training}, and discriminative common vectors project onto the
null space of the within-class scatter~\cite{cevikalp2005discriminative}. Our previous work stated
the range--null criterion for denoising autoencoders~\cite{bifis2023developing} and convolutional
layers~\cite{bifis2025orthocnn} under adversarial perturbation, and for DG with a learned
projection~\cite{bifis2026geometric}. All of these decompositions are global; ours is a field of
local decompositions, each fitted to the domain displacements at one chart of one class.

\paragraph{Local linear models and manifold statistics.} Mixtures of local linear models describe
data near curved manifolds~\cite{kambhatla1997dimension,tipping1999mixtures,hinton1997modeling},
and local coordinates can be aligned into global ones~\cite{zhang2004principal,roweis2000nonlinear,
tenenbaum2000global}. Tangent distance~\cite{simard1993efficient} and tangent
propagation~\cite{simard1992tangent} make a classifier invariant along known transformation
tangents, and the manifold tangent classifier learns the tangents from data~\cite{rifai2011manifold}.
Statistics on manifolds rest on the Riemannian center of mass~\cite{karcher1977riemannian}, the
exponential and logarithmic maps~\cite{pennec2006intrinsic} and principal geodesic
analysis~\cite{fletcher2004principal}, which selects tangent directions by variance; optimization
under orthogonality constraints uses retractions on the Grassmann and Stiefel
manifolds~\cite{edelman1998geometry,absil2008optimization}. Normalization makes the hypersphere
the natural geometry of embeddings~\cite{wang2017normface,wang2020understanding,
banerjee2005clustering,mettes2019hyperspherical}. We select the tangent directions to discard from
domain-indexed variation within a class, protect those toward rival classes, and use the measured
directions both as nuisance subspaces and as tangents that regularize the classifier.

\section{Preliminaries}
\label{sec:prelim}

\paragraph{Setting.} Let $\mathcal{I}$ index the source domains and $\{1,\dots,K\}$ the classes.
A frozen backbone maps an image to an embedding, normalized to the unit hypersphere $\Sd$. The
target domain is unseen: no target images, labels or domain identifiers are used. For class $k$,
$\Ik\subseteq\mathcal{I}$ is the set of source domains in which it is observed, and the
\emph{cell} $\mathcal{B}_{i|k}$ holds the $n_{i|k}$ embeddings of class $k$ from domain $i$.

\paragraph{The flat range--null decomposition.} A fat operator $\W\in\R^{m\times d}$ of full row
rank has row-space and null-space projectors
\begin{equation}
  \PR{\W}=\W\T(\W\W\T)^{-1}\W,\qquad \PN{\W}=\I-\PR{\W}.
  \label{eq:flatproj}
\end{equation}
Writing a class-$k$ embedding as a signal plus a residual, $\vz=\mathbf{s}_k+\mathbf{r}$, the
range--null criterion~\cite{bifis2023developing,bifis2025orthocnn,bifis2026geometric} requires
\begin{equation}
  \PN{\W}\,\mathbf{s}_k=\mathbf{0},\qquad \W\,\mathbf{r}=\mathbf{0},
  \label{eq:criterion}
\end{equation}
the signal in the row space and the residual in the null space. Each constraint alone admits a
degenerate solution, an operator that keeps everything or one that keeps nothing, and the pair
excludes both. Since the domain-invariant signal is unobservable, the flat
method~\cite{bifis2026geometric} uses the class centroid $\vmu_k$ as its proxy and the deviation
$\vz-\vmu_k$ as the residual, inserts $\W$ between the backbone and a linear head, and penalizes
the violations of \eqref{eq:criterion}. On frozen embeddings, the two terms are imposed as
inequality constraints on scale-free energy fractions, with Lagrange multipliers updated by a
proportional--integral controller~\cite{sohrabi2024pi} (\cref{app:flat}). Whatever its fitted
values, this decomposition is the same for every input.

\section{Method}
\label{sec:method}

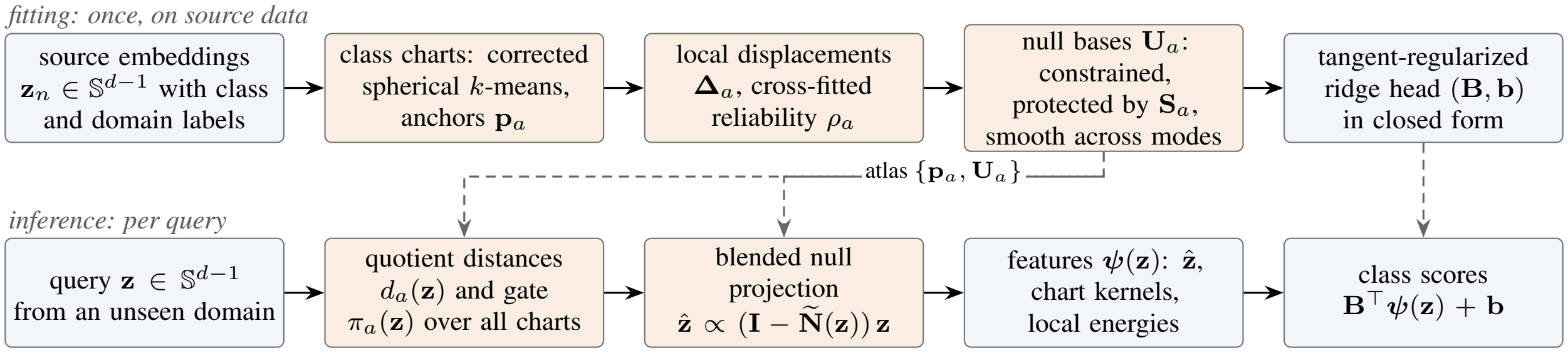
\begin{figure*}[t]
\centering
\begin{tikzpicture}[
  node distance=4.2mm,
  box/.style={draw=black!55, rounded corners=2pt, align=center, minimum height=11.5mm,
              text width=28mm, font=\footnotesize, inner sep=2pt, fill=clsone!6},
  geom/.style={box, fill=clstwo!12},
  arr/.style={-{Stealth[length=2mm]}, line width=0.6pt},
  feed/.style={-{Stealth[length=2mm]}, line width=0.6pt, densely dashed, black!60},
  rowlab/.style={font=\footnotesize\itshape, text=black!65, anchor=south west, inner sep=1pt}
]
\node[box]                 (f0) {source embeddings\\$\vz_n\in\Sd$ with class\\and domain labels};
\node[geom, right=of f0]   (f1) {class charts: corrected\\spherical $k$-means,\\anchors $\vp_a$};
\node[geom, right=of f1]   (f2) {local displacements\\$\Dm_a$, cross-fitted\\reliability $\rho_a$};
\node[geom, right=of f2]   (f3) {null bases $\U_a$: constrained,\\protected by $\Sm_a$,\\smooth across modes};
\node[box,  right=of f3]   (f4) {tangent-regularized\\ridge head $(\mathbf B,\mathbf b)$\\in closed form};
\node[box,  below=10mm of f0] (i0) {query $\vz\in\Sd$\\from an unseen domain};
\node[geom, right=of i0]   (i1) {quotient distances\\$d_a(\vz)$ and gate\\$\pi_a(\vz)$ over all charts};
\node[geom, right=of i1]   (i2) {blended null\\projection\\$\hat\vz\propto(\I-\Nb(\vz))\,\vz$};
\node[box,  right=of i2]   (i3) {features $\psiv(\vz)$: $\hat\vz$,\\chart kernels,\\local energies};
\node[box,  right=of i3]   (i4) {class scores\\$\mathbf B\T\psiv(\vz)+\mathbf b$};
\foreach \u/\v in {f0/f1,f1/f2,f2/f3,f3/f4,i0/i1,i1/i2,i2/i3,i3/i4} \draw[arr] (\u) -- (\v);
\draw[feed] (f3.south) -- ++(0,-2.6mm) -| (i1.north);
\draw[feed] ($(f3.south)+(0,-2.6mm)$) -| (i2.north);
\draw[feed] (f4.south) -- (i4.north);
\node[rowlab] at (f0.north west) {fitting: once, on source data};
\node[rowlab] at (i0.north west) {inference: per query};
\node[font=\scriptsize, fill=white, inner sep=1pt] at ($(f2.south)!0.5!(f3.south)+(0,-2.6mm)$)
  {atlas $\{\vp_a,\U_a\}$};
\end{tikzpicture}
\caption{\textbf{Fitting and inference.} The atlas and the head are fitted once from the frozen
source embeddings, and no network is trained. A query is routed through every chart without a
label or a domain identifier and projected by the blended null operator, and every feature the
head receives is computed after a null projection, the blended one or that of a chart.}
\label{fig:pipeline}
\end{figure*}

We replace the single decomposition by a field. \Cref{sec:sphere} recalls the geometry of the
sphere; \cref{sec:atlas,sec:residuals} build an atlas of class charts and estimate the domain
displacements at each; \cref{sec:nullspace,sec:proxy,sec:objective} define and fit a null space
per chart; \cref{sec:routing,sec:head} route a query through the field and classify it.
\Cref{fig:pipeline} shows the procedure, and \cref{alg:fit} in \cref{app:impl} lists it.

\subsection{Geometry on the hypersphere}
\label{sec:sphere}

For $\vx,\vz\in\Sd$, let $c=\vx\T\vz$, $\mathbf{u}=\vz-c\,\vx$ and
$\theta=\operatorname{atan2}(\norm{\mathbf u},c)$. The logarithmic and exponential maps and the
parallel transport along the shortest geodesic~\cite{pennec2006intrinsic} are
\begin{gather}
  \Logm{\vx}{\vz}=\frac{\theta}{\norm{\mathbf u}}\,\mathbf u,\qquad
  \Expm{\vx}{\vv}=\cos(\norm{\vv})\,\vx+\frac{\sin(\norm{\vv})}{\norm{\vv}}\,\vv,\nonumber\\
  \PT{\vx}{\vz}(\vv)=\vv-\frac{\vv\T\vz}{1+\vx\T\vz}\,(\vx+\vz).
  \label{eq:sphere}
\end{gather}
$\operatorname{Log}_{\vx}$ maps into the tangent space $T_{\vx}=\{\vv:\vv\T\vx=0\}$, a Euclidean
space in which the linear algebra of \cref{sec:prelim} applies, and $\Gamma$ is an isometry
between tangent spaces, defined except at antipodal points. Curvature enters only through the maps
that produce tangent vectors.

\subsection{An atlas of class charts}
\label{sec:atlas}

\paragraph{Centroids.} Each cell has mean $\vc_{i|k}$, and the class centroid
$\vmu_k=\abs{\Ik}^{-1}\sum_{i\in\Ik}\vc_{i|k}$ weights every source domain equally;
$\vp_k^\circ=\vmu_k/\norm{\vmu_k}$ is the \emph{class anchor}.

\paragraph{Modes.} Each class is divided into $J$ local regions, or \emph{modes}, which should
follow within-class variation (pose, subtype, typical scene) rather than the domains: a
``photograph of a dog'' mode and a ``painting of a dog'' mode would place the domain shift in the
partition, where it could not be removed. We therefore subtract the estimated cell displacement
before clustering,
\begin{equation}
  \widetilde\vz_n=\frac{\vz_n-\vc_{i_n|k_n}+\vmu_{k_n}}{\norm{\vz_n-\vc_{i_n|k_n}+\vmu_{k_n}}},
  \label{eq:corrected}
\end{equation}
and partition the corrected points of each class by spherical $k$-means~\cite{dhillon2001concept},
weighted by inverse cell size so that no large source domain dominates the modes. The corrected
points serve only this partition; every other quantity uses the original embeddings.

\paragraph{Charts.} For the chart $a=(k,j)$, mode $j$ of class $k$, let
$\mathcal{B}_{i|a}\subseteq\mathcal{B}_{i|k}$ be the members assigned to it, $n_{i|a}$ their
number and $\mathcal{I}_a$ the domains with $n_{i|a}>0$. The \emph{chart anchor} is the
normalized, domain-balanced mean
\begin{equation}
  \vp_a=\frac{\bar\vz_a}{\norm{\bar\vz_a}},\qquad
  \bar\vz_a=\frac{1}{\abs{\mathcal I_a}}\sum_{i\in\mathcal I_a}\frac{1}{n_{i|a}}
  \sum_{\vz\in\mathcal B_{i|a}}\vz .
  \label{eq:anchor}
\end{equation}
The non-empty modes form the set of charts $\charts$, with $\abs{\charts}\le KJ$; a chart may lack
samples from some source domain, a case handled below. The number of modes $J\in\{2,4,8\}$ is
shared by all classes and chosen by model selection.

\subsection{Local domain displacements}
\label{sec:residuals}

At a chart, we estimate the direction in which a change of domain moves a class-$k$ sample near
$\vp_a$, in $T_{\vp_a}$, as the domain mean of the logarithm centred across the domains present,
\begin{equation}
  \ellv_{i|a}=\mathbf m_{i|a}-\frac{1}{\abs{\mathcal I_a}}\sum_{i'\in\mathcal I_a}\mathbf m_{i'|a},
  \quad
  \mathbf m_{i|a}=\frac{1}{n_{i|a}}\sum_{\vz\in\mathcal B_{i|a}}\Logm{\vp_a}{\vz}.
  \label{eq:localshift}
\end{equation}
The same construction at $\vp_k^\circ$ over the whole class gives class-level displacements
$\mathbf g_{i|k}\in T_{\vp_k^\circ}$.

\paragraph{Partial pooling.} A mode with few samples from a domain cannot estimate that domain's
displacement reliably, and a mode that misses a domain cannot estimate it at all. Each chart is
given the effective count of its sparsest domain, $\neff_a=\min_{i\in\Ik}n_{i|a}$, which is zero
if the mode misses a domain of its class, and its local estimate is shrunk toward the class-level
one transported to the chart,
\begin{equation}
  \dlt_{i|a}=\rho_a\,\ellv_{i|a}+(1-\rho_a)\,\PT{\vp_k^\circ}{\vp_a}(\mathbf g_{i|k}),\quad
  \rho_a=\tanh(\omega_a\neff_a),
  \label{eq:shrink}
\end{equation}
with $\rho_a=0$ if $\neff_a=0$ or $\abs{\Ik}=1$, and a per-chart rate $\omega_a>0$ learned as
described below. This follows the partial pooling of empirical Bayes~\cite{efron1973stein}: a dense
chart relies on its own evidence, and a sparse one inherits a stable estimate from its class. The
stacked residuals of a chart are $\Dm_a=[\dlt_{i|a}]_{i\in\Ik}\in\R^{d\times\abs{\Ik}}$.

\begin{lemma}[Identifiability]
\label{lem:rank}
The columns of $\Dm_a$ sum to zero; hence $\operatorname{rank}\Dm_a\le\abs{\Ik}-1$.
\end{lemma}

Three source domains thus identify at most two directions of domain change at a chart, and two
identify one. The bound reflects the information in the data and sets the size of the null space
(\cref{sec:nullspace}); proofs are in \cref{app:proofs}.

\paragraph{Learned reliability.} A fixed rule such as $\rho=n/(n+20)$ trusts all modes of equal
size equally, although some modes undergo a domain shift of their own and others repeat their
class's. We keep the saturating shape of \eqref{eq:shrink} and learn one rate per chart. The rate
cannot be fitted on the chart's own samples, since a mode's own displacement always fits them
best and any in-sample criterion drives $\rho_a$ to one, so we use
cross-fitting~\cite{chernozhukov2018double}. Each cell is split into two stratified halves $A$
and $B$, routed through the same partition; for half $h$, with local displacements $\ellv^h_a$,
effective count $n^h_a$ and transported class displacements $\mathbf P^h_a$, the shrunk estimate
is scored against the local estimate of the other half $\bar h$,
\begin{equation}
  \mathcal L_a(\omega)=\sum_{h\in\{A,B\}}\fro{\tanh(\omega n^h_a)\big(\ellv^h_a-\mathbf P^h_a\big)
  +\mathbf P^h_a-\ellv^{\bar h}_a}^2 .
  \label{eq:crossfit}
\end{equation}
Since the halves share no samples, the noise of $\ellv^{\bar h}_a$ is independent of the estimate
it scores, and the expectation of \eqref{eq:crossfit} is the error of the shrunk estimate with
respect to the expected local displacement plus a term independent of $\omega$
(\cref{prop:crossfit}); this holds approximately, as both halves share the anchor and the
partition. A mode whose displacement is reproduced by the other half thus obtains a large rate,
and a mode whose apparent displacement is noise is pulled back to its class. The rate is learned
in log space with Adam from $\omega=1/20$, where $\tanh(n/20)\approx n/(n+20)$ for small $n$, at
the half-sample counts, and applied at the full count; a chart missing a domain in either half
takes a rate learned over the usable charts of its class, or over all classes.

\subsection{A null space per chart}
\label{sec:nullspace}

Each chart receives a null space, parameterized directly by an orthonormal basis, with null and
retained projectors
\begin{gather}
  \U_a\in\R^{d\times r_a},\quad \U_a\T\U_a=\I,\quad r_a\le\min\big(r_{\max},\abs{\Ik}-1\big),
  \nonumber\\
  \Nm_a=\U_a\U_a\T,\qquad \Rm_a=\I-\U_a\U_a\T .
  \label{eq:projectors}
\end{gather}
The cap $r_{\max}=2$ never binds here, since every fit uses three source domains or two, and a
direction is dropped if its initial singular value \eqref{eq:init} is below $10^{-6}$ of the
largest. The span of $\U_a$ estimates the directions along which a change of domain moves a sample
near $\vp_a$: the part of the normal space of the domain-invariant class region that the source
domains reveal. $\Rm_a$ retains everything else: the tangent space of that region and, up to the
budget $\epsilon_{\mathcal N}$ of \cref{sec:objective}, the directions toward rival classes. The
initial basis \eqref{eq:init} lies in $T_{\vp_a}$, so $\Rm_a$ initially also retains the radial
direction $\vp_a$, which keeps a projected point near its anchor before it is normalized back to
the sphere.

\begin{proposition}[Chart projectors are range--null projectors]
\label{prop:dual}
Let $r_a<d$, and let $\W_a\in\R^{(d-r_a)\times d}$ have orthonormal rows spanning the orthogonal
complement of $\spn(\U_a)$. Then $\mathcal{N}(\W_a)=\spn(\U_a)$, $\PR{\W_a}=\Rm_a$,
$\PN{\W_a}=\Nm_a$, and $\norm{\W_a\vv}=\norm{\Rm_a\vv}$ for every $\vv\in\R^d$.
\end{proposition}

Three consequences follow. First, the criterion transfers exactly: for $\W_a$,
\eqref{eq:criterion} reads $\U_a\T\mathbf s=\mathbf 0$ and $\Rm_a\mathbf r=\mathbf 0$, so every
chart carries the criterion, imposed on an operator that is never formed. Second, the
parameterization is dual to the flat one, which learns the rows of $\W$ spanning what is kept:
we learn the columns of $\U_a$, spanning what is discarded, $r_ad\le2d$ entries against
$(d-r_a)d$ for $\W_a$. Third, the null space is limited by identifiability (\cref{lem:rank}) rather than by the
shape of an operator: the flat method keeps a row space of at most $256$ dimensions, whereas a
chart keeps all but at most two dimensions and discards only what it has measured.

\begin{corollary}[The flat case]
\label{cor:flat}
If $\U_a=\U$ for every $a\in\charts$, the projection \eqref{eq:project} of \cref{sec:routing} is
the fixed map $\vz\mapsto\Rm\vz/\norm{\Rm\vz}$, $\Rm=\I-\U\U\T$, for every query and independently
of the gate. With $\W$ as in \cref{prop:dual}, this map is $\vz\mapsto\W\T(\W\vz/\norm{\W\vz})$:
a single global range--null decomposition followed by normalization.
\end{corollary}

The corollary recovers the \emph{form} of the flat method, one decomposition shared by every
input, not its fitted values: the two are the same kind of object at opposite ends of the
null-space dimension (\cref{tab:compare}), and a constant field has the form of the flat
decomposition.

\begin{table}[t]
\centering
\footnotesize
\setlength{\tabcolsep}{3.5pt}
\caption{The flat and the manifold range--null decompositions on a frozen embedding.}
\label{tab:compare}
\begin{tabular}{@{}lll@{}}
\toprule
 & Flat~\cite{bifis2026geometric} & Manifold (ours) \\
\midrule
Decomposition       & one, global            & per chart, blended per query \\
Parameterized side  & rows of $\W$ (kept)    & columns of $\U_a$ (discarded) \\
Null-space dim.     & $d-m\ge512$            & $r_a\le\abs{\Ik}-1$ \\
Signal proxy        & centroid $\vmu_k$      & rival directions $\Sm_a$ \\
Residual            & deviation $\vz-\vmu_k$ & local displacements $\Dm_a$ \\
Constraints         & learned multipliers    & learned multipliers \\
Classifier          & linear, cross-entropy  & tangent-regularized ridge \\
Gradient training   & $\W$ and the head      & bases; head in closed form \\
\bottomrule
\end{tabular}
\end{table}

\subsection{Protecting class-discriminative directions}
\label{sec:proxy}

The null loss of the flat method keeps the class centroids out of the null space,
$\PN{\W}\vmu_k=\mathbf 0$. Its direct analogue at a chart is vacuous, since the anchor's logarithm
is the zero vector, $\Logm{\vp_a}{\vp_a}=\mathbf 0$: a point carries no first-order information
about itself. To first order at $\vp_a$, the signal consists instead of the directions in which
the class differs from its rivals. We therefore protect the leading directions of the logarithms
of the rival anchors,
\begin{equation}
  \mathcal V_a=\big\{\Logm{\vp_a}{\vp^\circ_{k'}}:\ k'\neq k\big\},
  \label{eq:rivals}
\end{equation}
whose leading $q_a$ left singular vectors form an orthonormal basis $\Sm_a\in\R^{d\times q_a}$,
with $q_a\le\min(q,K-1)$ for a searched rank $q\in\{4,8,16\}$. Moving from $\vp_a$ along such a
direction moves a sample toward another class, so discarding it would remove a direction that tells
the two apart. The signal is thus \emph{localized}: estimated chart by chart in closed form, and
represented by directions rather than by a position. Unlike principal geodesic
analysis~\cite{fletcher2004principal}, which keeps the tangent directions of largest variance, we
discard directions selected from domain-indexed variation within a class and constrain them by
class-discriminative ones, using both labels through first-order statistics.

\subsection{Constrained fitting of the field}
\label{sec:objective}

Given $\Dm_a$ and $\Sm_a$, the two constraints of the criterion become two losses on the field of
bases $\{\U_a\}_{a\in\charts}$.

\paragraph{Range loss.} The fraction of local displacement energy left in the retained subspace,
averaged over charts with reliability weights, is
\begin{equation}
  \Lrm=\frac{1}{\sum_a\rho_a}\sum_{a\in\charts}\rho_a\,
  \frac{\fro{\Rm_a\Dm_a}^2}{\fro{\Dm_a}^2+\varepsilon}.
  \label{eq:lrange}
\end{equation}
By \cref{prop:dual} the numerator equals $\fro{\W_a\Dm_a}^2$: this is the flat range loss
evaluated per chart with the local operator, normalized to $[0,1]$ per chart.

\paragraph{Null loss.} The overlap of the null space with the protected subspace,
\begin{equation}
  \Lnm=\frac{1}{\abs{\charts}}\sum_{a\in\charts}\frac{\fro{\U_a\T\Sm_a}^2}{r_a\,q_a},
  \label{eq:lnull}
\end{equation}
is the flat null loss with the signal proxy of \cref{sec:proxy} in place of the centroid; each
term is the mean squared cosine between a null and a protected direction, in
$[0,1/\max(r_a,q_a)]$.

\paragraph{Smoothness.} Modes of one class should undergo related shifts (sketches of a sitting
and of a running dog differ from their photographs in related ways), and independent fits would
let sampling noise rotate neighbouring null spaces arbitrarily. A Grassmannian overlap
penalty~\cite{edelman1998geometry} couples the modes of each class,
\begin{equation}
  \Lsm=\operatorname*{mean}_{k,\,j<j'}\Big(1-\frac{\fro{\U_{k,j}\T\U_{k,j'}}^2}
  {\min(r_{k,j},r_{k,j'})}\Big),
  \label{eq:lsmooth}
\end{equation}
which is zero when the null space of one mode contains that of the other, in particular when they
coincide, and one when they are orthogonal. Without the constraints, its minimizers give each class
a single null space, and \cref{cor:flat} is the further case in which all classes share one.

\paragraph{Objective.} As for the flat method, the two terms of the criterion are inequality
constraints with learned multipliers, and smoothness is the quantity minimized:
\begin{equation}
  \min_{\{\U_a:\,\U_a\T\U_a=\I\}}\ \lambda_{\mathrm{SM}}\Lsm
  \quad\text{s.t.}\quad \Lrm\le\epsilon_{\mathcal R},\ \ \Lnm\le\epsilon_{\mathcal N},
  \label{eq:objective}
\end{equation}
through the Lagrangian $\lambda_{\mathrm{SM}}\Lsm+\lambda_{\mathcal R}(\Lrm-\epsilon_{\mathcal R})
+\lambda_{\mathcal N}(\Lnm-\epsilon_{\mathcal N})$, $\lambda_{\mathcal R},\lambda_{\mathcal N}
\ge0$. The multipliers start at zero and are updated after every step by the controller of the
flat method (\cref{app:flat}), with the constraint violations as error signals. The budgets are
directly interpretable: $\epsilon_{\mathcal R}$ is the admissible fraction of displacement energy
left in the retained subspace, and $\epsilon_{\mathcal N}$ the admissible mean squared cosine
between null and protected directions. The budgets and $\lambda_{\mathrm{SM}}$ are searched;
scaling the objective does not change its constrained minimizers, so $\lambda_{\mathrm{SM}}$ acts
through the finite primal--dual iteration, setting the pace of smoothness relative to the
multipliers.

\paragraph{Optimization.} We start from a basis that already avoids the protected directions,
\begin{equation}
  \U_a^{(0)}=\text{leading $r_a$ left singular vectors of }\big(\I-\Sm_a\Sm_a\T\big)\Dm_a,
  \label{eq:init}
\end{equation}
and take $200$ Adam steps at learning rate $0.03$, each followed by a QR retraction that restores
orthonormal columns~\cite{absil2008optimization}. The losses depend on each basis only through its
projector, so the objective is defined on the Grassmann manifold, and the retraction keeps every
iterate an orthonormal basis.

\begin{remark}[First moment by design]
\label{rem:moment}
The residuals $\dlt_{i|a}$ are cell means, so \eqref{eq:lrange} constrains the systematic part of
a domain's effect on a class rather than the instance-level scatter around it, for which at most
two directions per chart leave no room; the within-cell variation is left to the classifier.
\end{remark}

\subsection{Routing a query}
\label{sec:routing}

A query has neither a label nor a domain, so it is assigned to charts by position alone. For a
chart $a$, the quotient residual and the quotient distance are
\begin{equation}
  \mathbf q_a(\vz)=\Rm_a(\vz-\vp_a),\qquad d_a(\vz)=\norm{\mathbf q_a(\vz)}^2 .
  \label{eq:qdist}
\end{equation}
The distance ignores any separation from $\vp_a$ along the chart's nuisance directions,
$d_a(\vz+\U_a\mathbf c)=d_a(\vz)$ for every $\mathbf c\in\R^{r_a}$, so two points that differ only
by a domain change the chart has identified are equidistant from it. The chord $\vz-\vp_a$
replaces the logarithm because it is cheaper and agrees with it to first order near the anchor,
where the distance matters. The gate is a softmax over \emph{all} charts of all classes,
\begin{equation}
  \pi_a(\vz)=\frac{\exp\big(-d_a(\vz)/\tau_{\mathrm g}\big)}
  {\sum_{b\in\charts}\exp\big(-d_b(\vz)/\tau_{\mathrm g}\big)},
  \label{eq:gate}
\end{equation}
so prediction requires neither a label nor a domain identifier; it resembles the gate of a mixture
of local experts~\cite{jacobs1991adaptive}, with projections in place of predictors. The blended
null operator and the projected representation are
\begin{equation}
  \Nb(\vz)=\sum_{a\in\charts}\pi_a(\vz)\,\Nm_a,\qquad
  \hat\vz=\frac{\vz-\Nb(\vz)\,\vz}{\norm{\vz-\Nb(\vz)\,\vz}} .
  \label{eq:project}
\end{equation}
Each $\Nm_a$ is linear, but the weights depend on $\vz$, so $\vz\mapsto\hat\vz$ is nonlinear and
the blended operator $\Nb(\vz)$ varies continuously over the sphere: in this sense the decomposition is a field.

\begin{remark}[The blend is not a projector]
\label{rem:blend}
$\Nb(\vz)$ is symmetric with eigenvalues in $[0,1]$, and it is an orthogonal projector if and only
if all charts with positive weight share their null space (\cref{prop:blend}). In general it
attenuates rather than removes directions, most strongly those shared by the charts that carry
most of the gate weight, and it tends to $\Nm_a$ as the gate concentrates on chart $a$. The
decomposition is thus exact at the charts and approximate between them, more accurately the more
decisive the gate, which the searched temperature $\tau_{\mathrm g}$ controls.
\end{remark}

\subsection{Features and closed-form head}
\label{sec:head}

\paragraph{Features.} A linear classifier on $\hat\vz$ alone would give decision boundaries linear
in the projected representation. Two further feature blocks let the boundaries follow the atlas,
and both are computed from projected quantities. Each chart contributes a kernel in the quotient
geometry, $\kappa_a(\vz)=\exp(-d_a(\vz)/\tau_\kappa)$, centred by its source mean and scaled by a
global root-mean-square factor; like the prototypes of nearest-class-mean
classifiers~\cite{mensink2013distance,snell2017prototypical}, it measures proximity to a class
region, but after the nuisance directions have been removed. For each class $k$, the $M=32$ source
embeddings of class $k$ nearest the query are projected by the \emph{query's} blended operator and
stacked as the rows of $\mathbf Y_k(\vz)\in\R^{M\times d}$; with
$\mathbf Y_k\mathbf Y_k\T=\mathbf V_k\bm\Lambda_k\mathbf V_k\T$, eigenvalues
$\lambda_{k,1}\ge\lambda_{k,2}\ge\cdots$, and a rank $r\in\{1,2,4,8,16\}$, the \emph{local energy}
\begin{equation}
  E_{k,r}(\vz)=\sum_{\substack{\ell\le\min(r,M)\\ \lambda_{k,\ell}>\varepsilon}}
  \frac{\big(\mathbf v_{k,\ell}\T\mathbf Y_k\hat\vz\big)^2}{\lambda_{k,\ell}}
  \label{eq:energy}
\end{equation}
is the squared norm of the projection of $\hat\vz$ onto the leading $r$-dimensional singular
subspace of its (uncentred) class-$k$ neighbourhood. It measures how well a low-dimensional linear model of
class $k$ \emph{near the query} accounts for the query: a per-class subspace
classifier~\cite{wright2009robust,hamm2008grassmann} made local, with a neighbourhood that follows
the query rather than a fixed partition. During fitting the query is excluded from its own
neighbourhood, and the energies are standardized per rank with statistics shared across classes.
The feature vector is
\begin{equation}
  \psiv(\vz)=\big[\hat\vz;\ (\kappa_a(\vz))_{a\in\charts};\ (E_{k,r}(\vz))_{k,r}\big]\in\R^p,
  \quad p=d+\abs{\charts}+5K.
  \label{eq:features}
\end{equation}
No parallel path carries the raw embedding: the three blocks are functions of the same
query-conditioned decomposition, giving the classifier several views of the retained geometry but
no route around it.

\paragraph{Tangent-regularized head.} The atlas also supplies realistic perturbations of a source
sample, along the directions in which the source data indicate that a change of domain would move
it. For a source embedding $\vz_n$ whose corrected point \eqref{eq:corrected} lies in chart $a$ of
class $k$, we draw $\xi_i\sim\mathcal N(0,1)$ and set
\begin{equation}
  \vv_n=\frac{1}{\sqrt{\abs{\Ik}}}\sum_{i\in\Ik}\xi_i\,\dlt_{i|a},\qquad
  \vz_n^+=\Expm{\vz_n}{\PT{\vp_a}{\vz_n}(\vv_n)},
  \label{eq:augment}
\end{equation}
with the geodesic length capped at $0.5$ radians: a displacement drawn in the chart's span of
domain shifts, transported to the sample and applied along the geodesic. The secant
$\Delta\psiv_n=\psiv(\vz_n^+)-\psiv(\vz_n)$ records how the features respond. With one-hot targets
$\mathbf t_n\in\R^K$ and sample weights $w_n$, the head solves
\begin{multline}
  \min_{\mathbf B,\mathbf b}\ \sum_n w_n\norm{\mathbf B\T\psiv_n+\mathbf b-\mathbf t_n}^2
  +\nu\fro{\mathbf B}^2\\
  +\gamma\sum_n w_n\norm{\mathbf B\T\Delta\psiv_n}^2,
  \label{eq:ridge}
\end{multline}
a weighted ridge regression~\cite{hoerl1970ridge} whose last term asks the predictions to be
invariant along the measured domain directions: a closed-form relative of tangent
propagation~\cite{simard1992tangent}, with tangents supplied by the atlas rather than by a known
transformation group. After weighted centring, with $\mathbf X_c$, $\mathbf T_c$ and
$\bm\Delta_\psi$ stacking the centred $\psiv_n\T$ and $\mathbf t_n\T$ and the secants
$\Delta\psiv_n\T$ as rows and
$\bm\Omega=\operatorname{diag}(w_n)$,
\begin{equation}
  \mathbf B=\big(\mathbf X_c\T\bm\Omega\mathbf X_c+\gamma\bm\Delta_\psi\T\bm\Omega\bm\Delta_\psi
  +\nu\I\big)^{-1}\mathbf X_c\T\bm\Omega\mathbf T_c,
  \label{eq:ridgesol}
\end{equation}
and $\mathbf b=\bar{\mathbf t}-\mathbf B\T\bar\psiv$, computed in double precision through a
symmetric eigendecomposition. Invariance thus operates at two levels: the projection suppresses the
identified nuisance coordinates, and the penalty regularizes the decision function along the
remaining source-supported domain motions.

\paragraph{Sample weights.} The weights balance the source domains, $w_n\propto1/n_{i_n}$ with
$n_i$ the number of training samples of domain $i$, and flatten the class prior with strength
$\alpha\in[0,1]$ through a factor $(\bar n/n_{k_n})^{\alpha}$, with $n_k$ the class count and
$\bar n$ its mean. The strength is estimated from source data alone: each source domain is held
out in turn, its class prior is predicted by the pooled prior of the others, and the
Jensen--Shannon error of this prediction is divided by that of the uniform prior. If the pooled
prior predicts no better than the uniform one, $\alpha=1$ and the prior is flattened completely;
otherwise it is retained in proportion. This matters on TerraIncognita, where class priors differ
sharply between camera locations.

\section{Experiments}
\label{sec:experiments}

\paragraph{Data and protocol.} We use four DomainBed benchmarks~\cite{gulrajani2020search} with
four domains each: PACS~\cite{li2017deeper} ($K=7$), VLCS~\cite{fang2013unbiased} ($K=5$),
Office-Home~\cite{venkateswara2017deep} ($K=65$) and TerraIncognita~\cite{beery2018recognition}
($K=10$), whose domains differ in rendering style, collection bias and camera-trap location
(\cref{tab:datasets}). Every image is embedded once by a frozen DINOv3
ViT-B/16~\cite{simeoni2025dinov3}, whose CLS token gives $d=768$, and all methods use the same
cached embeddings. For each benchmark and method, the sweep draws $20$ hyperparameter
configurations and $3$ trials and runs each on all four single-domain and six pair-domain
holdouts, $600$ fits in total; the pair holdouts provide the validation folds for
leave-one-domain-out selection. We report average target accuracy under all three DomainBed
criteria: training-domain validation and leave-one-domain-out, which use only source data, and
oracle test-domain selection.

\paragraph{Methods compared.} \emph{Linear probe}: a linear classifier trained on the frozen
embedding with cross-entropy, that is, DomainBed's ERM without a featurizer. \emph{Flat
range--null}~\cite{bifis2026geometric}: the projection $\W\in\R^{m\times768}$ followed by a linear
head, trained with cross-entropy under the range and null constraints with learned multipliers
(\cref{app:flat}), with $m\in[8,256]$ and both budgets searched; its residual is measured from the
class centroid, and its between-domain part $\vc_{i|k}-\vmu_k$ is the flat counterpart of
\eqref{eq:localshift}. CORAL is not used, since it contributes no gradient when the backbone is
frozen. \emph{Manifold range--null}: our method.

\paragraph{Hyperparameters.} Our method searches nine: $J\in\{2,4,8\}$; the ridge strength $\nu$
and tangent weight $\gamma$, each from seven values on an approximately logarithmic grid, from
$0.1$ to $100$ and from $0$ to $30$; the budgets $\epsilon_{\mathcal R}$ and $\epsilon_{\mathcal
N}$; $\lambda_{\mathrm{SM}}$, log-uniform on $[0.01,1]$; $q\in\{4,8,16\}$; and the temperatures
$\tau_{\mathrm g}$ and $\tau_\kappa$, with three values each. The reliability rates are learned
within every fit. Fixed throughout are $r_{\max}=2$, $M=32$, the energy ranks, the geodesic cap and
the geometry optimizer (\cref{tab:config}).

\begin{table}[t]
\centering
\footnotesize
\setlength{\tabcolsep}{3.6pt}
\caption{Average target accuracy (\%) on frozen DINOv3 ViT-B/16 embeddings under the three
DomainBed model-selection criteria, $600$ fits per benchmark and method. The flat method is the
range--null projection of~\cite{bifis2026geometric} on the same embeddings, whose form a constant
field of ours recovers (\cref{cor:flat}). Best in each column of each block in bold.}
\label{tab:main}
\begin{tabular}{@{}lccccc@{}}
\toprule
Method & PACS & VLCS & Office-Home & TerraInc. & Avg \\
\midrule
\multicolumn{6}{@{}l}{\emph{Training-domain validation}} \\
Linear probe          & 92.5 & 77.1 & 86.5 & 54.1 & 77.6 \\
Flat range--null      & 93.5 & 78.0 & 86.6 & \textbf{54.7} & 78.2 \\
Manifold range--null  & \textbf{96.4} & \textbf{78.9} & \textbf{87.0} & 54.4 & \textbf{79.2} \\
\midrule
\multicolumn{6}{@{}l}{\emph{Leave-one-domain-out}} \\
Linear probe          & 92.5 & 76.6 & 86.5 & 54.8 & 77.6 \\
Flat range--null      & 94.7 & 77.4 & 86.7 & \textbf{56.0} & 78.7 \\
Manifold range--null  & \textbf{96.3} & \textbf{78.3} & \textbf{87.0} & 54.4 & \textbf{79.0} \\
\midrule
\multicolumn{6}{@{}l}{\emph{Oracle (test-domain validation)}} \\
Linear probe          & 94.7 & 77.8 & 86.5 & 56.9 & 79.0 \\
Flat range--null      & 95.9 & 78.7 & 86.4 & \textbf{57.7} & \textbf{79.7} \\
Manifold range--null  & \textbf{96.9} & \textbf{79.4} & \textbf{87.1} & 54.4 & 79.5 \\
\bottomrule
\end{tabular}
\end{table}

\paragraph{Best average under source-only selection.} \Cref{tab:main} compares the three methods
on the same embeddings under the same protocol. Under training-domain validation, our method
averages $79.2\%$ over the four benchmarks, against $78.2\%$ for the flat method and $77.6\%$ for
the linear probe; under leave-one-domain-out selection it averages $79.0\%$, against $78.7\%$ and
$77.6\%$. Under oracle selection it reaches $79.5\%$, against $79.7\%$ for the flat method and
$79.0\%$ for the probe.

\paragraph{PACS, VLCS and Office-Home.} On these benchmarks our method improves on the flat method
under every criterion, by $1.0$ to $2.9$ points on PACS, $0.7$ to $0.9$ on VLCS and $0.3$ to $0.7$
on Office-Home, and on the linear probe in every cell. Under leave-one-domain-out selection it
reaches $96.3\%$ on PACS, $78.3\%$ on VLCS and $87.0\%$ on Office-Home. On PACS it halves the error
of the linear probe under both source-only criteria, from $7.5\%$ to $3.6\%$ and $3.7\%$, and
reduces that of the flat method by $45\%$ and $30\%$. The gains are largest on PACS, whose domains
differ most in rendering style, and smallest on Office-Home, where the frozen embedding already
exceeds $86\%$.

\paragraph{TerraIncognita.} On TerraIncognita our method reaches $54.4\%$ under all three criteria,
above the linear probe under training-domain validation ($54.1\%$). On this benchmark the flat
method with learned multipliers is the strongest of the three under every criterion ($54.7\%$,
$56.0\%$ and $57.7\%$).

\paragraph{Cost.} No network is trained. The backbone is evaluated once per image, and everything
else is fitted on the cached embeddings: one SVD of a $d\times\abs{\Ik}$ matrix per chart for
\eqref{eq:init}, one QR factorization of a $d\times2$ matrix per chart at each of the $200$
geometry steps, two passes of the feature map over the source data (original and displaced
points), and one linear solve in dimension $p$, at most $d+65J+325$ on Office-Home. The field is
fitted once, rather than at every training step of a network.

\section{Conclusion}
\label{sec:conclusion}

We generalized the range--null decomposition from one global subspace to a field of local
subspaces on the hypersphere of a frozen foundation-model embedding. Each class is described by
several charts, each carrying a null space fitted to the local displacements between source
domains, kept away from the directions toward rival classes and coupled to the other charts of its
class, and a query is projected through a blend of the decompositions of nearby charts. Every chart
carries the range--null decomposition of an operator that is never formed, and a constant field
has the form of the flat decomposition; the signal proxy becomes a set of local directions, and the
null space at each chart is sized by what the source domains identify. On frozen DINOv3 embeddings
under the DomainBed protocol, the method attains the best four-benchmark average under both
source-only criteria and improves on the flat decomposition on PACS, VLCS and Office-Home under
every criterion, without training a network.

\paragraph{Limitations.} The decomposition is exact at the charts (\cref{prop:dual}), and the
constraints hold up to the searched budgets; between charts, the blended operator interpolates the
chart projectors (\cref{rem:blend}), with a sharpness set by the gate temperature. The rank cap,
the neighbourhood size $M$ and the geodesic cap are fixed, and the experiments use one frozen
backbone on four benchmarks.

{
    \small
    \bibliographystyle{ieeenat_fullname}
    \bibliography{main}
}

\clearpage
\setcounter{page}{1}
\maketitlesupplementary
\appendix
\setcounter{topnumber}{3}
\renewcommand{\topfraction}{0.95}
\renewcommand{\textfraction}{0.05}
\renewcommand{\floatpagefraction}{0.9}

\section{Proofs}
\label{app:proofs}

\paragraph{Proof of \cref{lem:rank}.} By \eqref{eq:localshift},
$\sum_{i\in\mathcal I_a}\ellv_{i|a}=\sum_{i}\mathbf m_{i|a}-\sum_{i'}\mathbf m_{i'|a}=\mathbf 0$,
and in the same way $\sum_{i\in\Ik}\mathbf g_{i|k}=\mathbf 0$. If $\rho_a>0$, then $\neff_a>0$, so
every domain of $\Ik$ is present in the mode; since a mode of class $k$ only contains samples from
domains in $\Ik$, $\mathcal I_a=\Ik$, and by the linearity of $\Gamma$,
\[
  \sum_{i\in\Ik}\dlt_{i|a}
  =\rho_a\sum_{i\in\Ik}\ellv_{i|a}+(1-\rho_a)\,\PT{\vp_k^\circ}{\vp_a}\Big(\sum_{i\in\Ik}
  \mathbf g_{i|k}\Big)=\mathbf 0 .
\]
If $\rho_a=0$, then $\dlt_{i|a}=\PT{\vp_k^\circ}{\vp_a}(\mathbf g_{i|k})$ and the sum vanishes
again. Hence $\Dm_a\mathbf 1=\mathbf 0$: the row space of $\Dm_a$ is orthogonal to $\mathbf 1$, so
it has dimension at most $\abs{\Ik}-1$, and so does the column space. \hfill$\square$

\paragraph{Proof of \cref{prop:dual}.} The rows of $\W_a$ are orthonormal, so
$\W_a\W_a\T=\I$ and $\PR{\W_a}=\W_a\T(\W_a\W_a\T)^{-1}\W_a=\W_a\T\W_a$. The columns of $\W_a\T$
together with those of $\U_a$ form an orthonormal basis of $\R^d$, so
$\W_a\T\W_a+\U_a\U_a\T=\I$. This gives $\PR{\W_a}=\Rm_a$ and $\PN{\W_a}=\Nm_a$, and since the
null space of $\W_a$ is the range of $\PN{\W_a}$, $\mathcal N(\W_a)=\spn(\U_a)$. Finally,
$\norm{\W_a\vv}^2=\vv\T\W_a\T\W_a\vv=\vv\T\Rm_a\vv=\norm{\Rm_a\vv}^2$, because $\Rm_a$ is
symmetric and idempotent. \hfill$\square$

\paragraph{Proof of \cref{cor:flat}.} If $\U_a=\U$ for all $a$, then $\Nb(\vz)=\sum_a\pi_a(\vz)
\U\U\T=\U\U\T$, because the gate weights sum to one. Hence $\vz-\Nb(\vz)\vz=\Rm\vz$ and
$\hat\vz=\Rm\vz/\norm{\Rm\vz}$ for every $\vz$ with $\Rm\vz\neq\mathbf 0$. By \cref{prop:dual},
$\Rm=\W\T\W$ and $\norm{\Rm\vz}=\norm{\W\vz}$, so $\hat\vz=\W\T(\W\vz/\norm{\W\vz})$.
\hfill$\square$

\begin{proposition}[The blended operator]
\label{prop:blend}
Let $\pi_a\ge0$ with $\sum_a\pi_a=1$, let $\charts_+=\{a:\pi_a>0\}$, and let
$\Nb=\sum_a\pi_a\Nm_a$. Then (i)~$\Nb$ is symmetric with eigenvalues in $[0,1]$; (ii)~$\Nb\vv=\vv$
if and only if $\vv\in\spn(\U_a)$ for every $a\in\charts_+$; and (iii)~$\Nb$ is an orthogonal
projector if and only if $\Nm_a=\Nm_b$ for all $a,b\in\charts_+$.
\end{proposition}

\begin{proof}
(i)~$\Nb$ is a convex combination of symmetric matrices, and for a unit vector $\vv$,
$\vv\T\Nb\vv=\sum_a\pi_a\norm{\Nm_a\vv}^2\in[0,1]$. (ii)~If $\vv\in\spn(\U_a)$ for every
$a\in\charts_+$, then $\Nb\vv=\sum_a\pi_a\vv=\vv$. Conversely, $\Nb\vv=\vv$ gives
$\sum_a\pi_a\norm{\Nm_a\vv}^2=\vv\T\Nb\vv=\norm{\vv}^2=\sum_a\pi_a\norm{\vv}^2$; since
$\norm{\Nm_a\vv}\le\norm{\vv}$ for each $a$, equality holds for every $a\in\charts_+$, and an
orthogonal projector preserves the norm of $\vv$ only if $\vv$ lies in its range. (iii)~If all
$\Nm_a$ with $a\in\charts_+$ are equal, $\Nb$ is that projector. Conversely, let $\Nb$ be an
orthogonal projector. Every $\vv$ in its range satisfies $\Nb\vv=\vv$, hence $\Nm_a\vv=\vv$ for
every $a\in\charts_+$ by (ii); every $\vv$ in its null space satisfies
$0=\vv\T\Nb\vv=\sum_a\pi_a\norm{\Nm_a\vv}^2$, hence $\Nm_a\vv=\mathbf 0$ for every $a\in\charts_+$.
Since $\R^d$ is the direct sum of the range and the null space of $\Nb$, each $\Nm_a$ with
$a\in\charts_+$ agrees with $\Nb$ on both, so $\Nm_a=\Nb$.
\end{proof}

The softmax gate \eqref{eq:gate} gives every chart a positive weight, and as the weights
concentrate on one chart $a$, $\Nb(\vz)\to\Nm_a$ by continuity.

\begin{proposition}[Cross-fitting]
\label{prop:crossfit}
For one chart and one half $h$, let $\mathbf F^h(\omega)=\tanh(\omega n^h_a)(\ellv^h_a-\mathbf
P^h_a)+\mathbf P^h_a$ be the shrunk estimate of half $h$, and let
$\ellv^\ast=\mathbb E[\ellv^{\bar h}_a]$. If $\ellv^{\bar h}_a$ is independent of
$(\ellv^h_a,\mathbf P^h_a)$, then
\[
  \mathbb E\fro{\mathbf F^h(\omega)-\ellv^{\bar h}_a}^2
  =\mathbb E\fro{\mathbf F^h(\omega)-\ellv^\ast}^2+\mathbb E\fro{\ellv^{\bar h}_a-\ellv^\ast}^2,
\]
and the last term does not depend on $\omega$.
\end{proposition}

\begin{proof}
Write $\ellv^{\bar h}_a=\ellv^\ast+\mathbf e$ with $\mathbb E[\mathbf e]=\mathbf 0$. Expanding the
square, $\mathbb E\fro{\mathbf F^h-\ellv^{\bar h}_a}^2=\mathbb E\fro{\mathbf F^h-\ellv^\ast}^2
-2\,\mathbb E\langle\mathbf F^h-\ellv^\ast,\mathbf e\rangle_F+\mathbb E\fro{\mathbf e}^2$. By
independence the cross term factorizes as $\langle\mathbb E[\mathbf F^h]-\ellv^\ast,
\mathbb E[\mathbf e]\rangle_F=0$. The last term involves only the other half.
\end{proof}

Summing over $h\in\{A,B\}$, the expectation of \eqref{eq:crossfit} is the summed error of the two
shrunk estimates with respect to the expected local displacement, plus a constant, so minimizing
it in $\omega$ targets that error. The independence assumption holds approximately, because the
anchor and the mode partition are fitted on all source samples, which also keeps chart identities
consistent between the halves and the full fit.

\paragraph{Ranges of the losses.} For orthonormal $\U\in\R^{d\times r}$ and $\Sm\in\R^{d\times q}$,
$\fro{\U\T\Sm}^2=\sum_j\norm{\U\T\mathbf s_j}^2\le q$, since $\U\T$ does not increase norms, and by
symmetry $\fro{\U\T\Sm}^2\le r$. Hence each term of \eqref{eq:lnull} lies in
$[0,\min(r_a,q_a)/(r_aq_a)]=[0,1/\max(r_a,q_a)]$, and each term of \eqref{eq:lsmooth} in $[0,1]$.
Each term of \eqref{eq:lrange} lies in $[0,1)$ because $\Rm_a$ is an orthogonal projector,
$\fro{\Rm_a\Dm_a}\le\fro{\Dm_a}$, and $\varepsilon>0$. The invariance of the quotient distance
follows from $\Rm_a\U_a=\mathbf 0$: $\mathbf q_a(\vz+\U_a\mathbf c)=\mathbf q_a(\vz)$.

\begin{table}[t]
\centering
\footnotesize
\setlength{\tabcolsep}{2.5pt}
\caption{Domains and images per domain of the four benchmarks.}
\label{tab:datasets}
\begin{tabular}{@{}lcl@{}}
\toprule
Dataset & $K$ & Domains (images) \\
\midrule
PACS & 7 & Art painting (2{,}048), Cartoon (2{,}344), \\
     &   & Photo (1{,}670), Sketch (3{,}929) \\
VLCS & 5 & Caltech101 (1{,}415), LabelMe (2{,}656), \\
     &   & SUN09 (3{,}282), VOC2007 (3{,}376) \\
Office-Home & 65 & Art (2{,}427), Clipart (4{,}365), \\
            &    & Product (4{,}439), Real World (4{,}357) \\
TerraIncognita & 10 & L100 (4{,}879), L38 (9{,}767), \\
               &    & L43 (4{,}020), L46 (6{,}122) \\
\bottomrule
\end{tabular}
\end{table}

\section{The flat method on frozen embeddings}
\label{app:flat}

The flat method~\cite{bifis2026geometric} inserts $\W\in\R^{m\times d}$ between the frozen
embedding and a linear head and solves
\begin{equation}
  \min_{\W,\ \text{head}}\ \mathcal L_{\mathrm{CE}}
  \quad\text{s.t.}\quad g_{\mathcal R}\le\epsilon_{\mathcal R},\quad g_{\mathcal N}\le
  \epsilon_{\mathcal N},
\end{equation}
through the Lagrangian $\mathcal L_{\mathrm{CE}}+\lambda_{\mathcal R}(g_{\mathcal R}-
\epsilon_{\mathcal R})+\lambda_{\mathcal N}(g_{\mathcal N}-\epsilon_{\mathcal N})$,
$\lambda_{\mathcal R},\lambda_{\mathcal N}\ge0$. The constraints are scale-free energy fractions,
\begin{equation}
  g_{\mathcal R}=\frac{\sum_n\norm{\mathbf P\mathbf r_n}^2}{\sum_n\norm{\mathbf r_n}^2},\quad
  g_{\mathcal N}=\frac{\sum_k\norm{(\I-\mathbf P)\vmu_k}^2}{\sum_k\norm{\vmu_k}^2},
\end{equation}
with $\mathbf P=\W\T(\W\W\T+\varepsilon\I)^{-1}\W$ the row-space projector of \eqref{eq:flatproj}
in regularized form and $\mathbf r_n=\vz_n-\vmu_{k_n}$ the residuals of the samples in the batch.
Since $\mathbf P\mathbf r=\mathbf 0$ if and only if $\W\mathbf r=\mathbf 0$, $g_{\mathcal R}$
vanishes exactly when the second part of \eqref{eq:criterion} holds for every residual, and
$g_{\mathcal N}$ decreases toward zero as the centroids enter the row space, reaching zero in the
limit $\varepsilon\to0$. Both fractions lie in $[0,1]$ and do not depend on the scale of the
embeddings.

\paragraph{Multiplier updates.} The multipliers start at zero and are updated after every
optimizer step by the $\nu$PI controller of~\cite{sohrabi2024pi}, with the violations
$e_j=g_j-\epsilon_j$ as error signals: an integral term accumulates $0.05\,e_j$ and is clipped at
zero, a proportional term adds an exponential moving average (coefficient $0.9$) of the violation
with unit gain, and the multiplier is their sum, again clipped at zero. With zero proportional
gain the update reduces to projected dual ascent, $\lambda_j\leftarrow[\lambda_j+0.05\,e_j]_+$. A
constraint that holds with slack leaves its multiplier at zero. The budgets $\epsilon_{\mathcal R}$
and $\epsilon_{\mathcal N}$ are searched together with the projection dimension $m\in[8,256]$, the
learning rate and the weight decay, with the same number of draws as for the linear probe. The
same controller updates the multipliers of \eqref{eq:objective}, with $\Lrm$ and $\Lnm$ in place
of $g_{\mathcal R}$ and $g_{\mathcal N}$.

\section{Implementation details}
\label{app:impl}

\Cref{alg:fit} lists the fitting procedure and \cref{tab:config} the configuration of our method.
Searched values are drawn independently for each of the $20$ hyperparameter configurations of the
DomainBed sweep, and everything else is fixed. The sweep also draws a learning rate, a batch size
and a weight decay for every algorithm, so that a given hyperparameter seed corresponds to the same
draw across algorithms; our method, fitted in closed form, does not use them. Fitting is
deterministic once the data split and the seeded draw of \eqref{eq:augment} are fixed.

\begin{algorithm}[t]
\caption{Fitting the field and the head (source data only).}
\label{alg:fit}
\small
\begin{algorithmic}[1]
\Require normalized source embeddings $\vz_n$ with class $k_n$ and domain $i_n$
\State cell means, centroids $\vmu_k$ and corrected points \eqref{eq:corrected}
\State $J$ modes per class by weighted spherical $k$-means; anchors \eqref{eq:anchor}
\State local and class displacements \eqref{eq:localshift}; rates $\omega_a$ by
       cross-fitting \eqref{eq:crossfit}; shrinkage \eqref{eq:shrink}
\State protected bases $\Sm_a$ from \eqref{eq:rivals}; initial bases \eqref{eq:init}
\For{$t=1,\dots,200$}
  \State Adam step on the Lagrangian of \eqref{eq:objective}; QR retraction of every $\U_a$;
         multiplier update
\EndFor
\State routing, projection and features \eqref{eq:qdist}--\eqref{eq:features} of every source sample
\State one displaced point per sample \eqref{eq:augment}; feature secants $\Delta\psiv_n$
\State solve \eqref{eq:ridgesol} for the head $(\mathbf B,\mathbf b)$
\Ensure atlas $\{\vp_a,\U_a\}_{a\in\charts}$ and head; a query is scored by
        $\mathbf B\T\psiv(\vz)+\mathbf b$
\end{algorithmic}
\end{algorithm}

\begin{table}[t]
\centering
\footnotesize
\setlength{\tabcolsep}{3pt}
\caption{Configuration of the manifold range--null method.}
\label{tab:config}
\begin{tabular}{@{}l>{\raggedright\arraybackslash}p{5.15cm}@{}}
\toprule
Backbone & DINOv3 ViT-B/16~\cite{simeoni2025dinov3}, frozen; CLS embeddings cached once,
           $\ell_2$-normalized, $d=768$ \\
Training & no network is trained; one fit per sweep job \\
\midrule
\multicolumn{2}{@{}l}{\emph{Searched}} \\
Modes per class $J$ & $\{2,4,8\}$ \\
Ridge strength $\nu$ & $\{0.1,0.3,1,3,10,30,100\}$ \\
Tangent weight $\gamma$ & $\{0,0.1,0.3,1,3,10,30\}$ \\
Budgets $\epsilon_{\mathcal R},\epsilon_{\mathcal N}$ & an energy fraction and a mean squared
           cosine, both in $[0,1]$ \\
Smoothness $\lambda_{\mathrm{SM}}$ & $10^{\,\mathcal U(-2,0)}$ \\
Protected rank $q$ & $\{4,8,16\}$, capped at $K-1$ \\
Temperatures & $\tau_{\mathrm g}\in\{0.05,0.1,0.2\}$, $\tau_\kappa\in\{0.1,0.2,0.5\}$ \\
\midrule
\multicolumn{2}{@{}l}{\emph{Fixed}} \\
Reliability & $\rho_a=\tanh(\omega_a\neff_a)$; $\omega_a$ learned per chart by cross-fitting,
              Adam in log space from $1/20$ \\
Null rank cap & $r_{\max}=2$ (never binding: at most three source domains) \\
Geometry & Adam, learning rate $0.03$, $200$ steps, QR retraction after each \\
Multipliers & $\lambda_{\mathcal R},\lambda_{\mathcal N}$ learned from $0$ by the controller of
              \cref{app:flat} \\
Local energies & $M=32$ neighbours per class, ranks $\{1,2,4,8,16\}$ \\
Augmentation & one Gaussian draw per sample in the chart's span of shifts, geodesic cap
               $0.5$\,rad \\
Sample weights & inverse domain size times class-prior flattening of estimated strength
                 $\alpha$ \\
\bottomrule
\end{tabular}
\end{table}

\paragraph{Datasets.} \Cref{tab:datasets} gives the domains and the number of images per domain,
counted from the dataset directories read by the DomainBed loaders, which fix the splits. The
domains differ in rendering style on PACS and Office-Home, in collection bias on VLCS, and in
background, illumination and camera placement on TerraIncognita.

\end{document}